\pdfoutput=1
\documentclass[letterpaper]{article}
\usepackage[preprint]{aaai2027}
\copyrighttext{Preprint. Accepted to AAAI 2027.}

\usepackage[hyphens]{url}
\usepackage{graphicx}
\usepackage{natbib}
\usepackage{caption}
\usepackage{booktabs}
\usepackage{amsmath}
\usepackage{amssymb}

\usepackage{algorithm}
\usepackage{algpseudocode}
\usepackage{array}
\usepackage{multirow}
\usepackage{tabularx}
\usepackage[skins,breakable]{tcolorbox}

\newcommand{\method}{AffordHarness}

\newtcolorbox{promptbox}[1]{
  enhanced,
  breakable,
  colback=gray!8,
  colframe=gray!45,
  boxrule=0.45pt,
  arc=2mm,
  left=2mm,
  right=2mm,
  top=1.5mm,
  bottom=1.5mm,
  before skip=6pt,
  after skip=8pt,
  fonttitle=\bfseries\small,
  fontupper=\small,
  title={#1},
  title after break={#1 (continued)}
}

\title{Harnessing MLLMs through Stateful Active Perception for 3D Fine-Grained Embodied Reasoning}

\author{
    Xianbin~Yang\textsuperscript{\rm 1,\rm 2,\rm 3},
    Shan~Zhang\textsuperscript{\rm 4},
    Yifan~Xu\textsuperscript{\rm 5},\\
    Yaguang~Song\textsuperscript{\rm 2},
    Xiaoshan~Yang\textsuperscript{\rm 1,\rm 2,\rm 3}\corresponding,
    Changsheng~Xu\textsuperscript{\rm 1,\rm 2,\rm 3}
}
\affiliations{
    \textsuperscript{\rm 1}State Key Laboratory of Multimodal Artificial Intelligence Systems (MAIS),\\
    Institute of Automation, Chinese Academy of Sciences\\
    \textsuperscript{\rm 2}Peng Cheng Laboratory \quad
    \textsuperscript{\rm 3}School of Artificial Intelligence, University of Chinese Academy of Sciences\\
    \textsuperscript{\rm 4}Adelaide University \quad
    \textsuperscript{\rm 5}King Abdullah University of Science and Technology (KAUST)
}

\begin{document}
\maketitle

\begin{abstract}
Embodied agents need to locate the fine-grained functional elements that an interaction actually acts on. Given a 3D scene and a natural-language instruction, the model must predict the target affordance region together with its manipulation motion. Existing methods formulate this task as a single-pass (perception–reasoning-answer) problem, where all predictions are made from a fixed global observation. When critical fine-grained evidence is distant or visually ambiguous, no amount of additional reasoning can recover information that was never perceived, leading to incorrect affordance localization and manipulation prediction. However, current 3D fine-grained affordance reasoners are stateless, and they cannot actively decide when and where to acquire the informative visual evidence required for fine-grained embodied reasoning. We propose \method{}, a training-free harness that equips a frozen MLLM with the infrastructure for iterative active perception. \method{} identifies ambiguous affordance regions, actively acquires informative fine-grained observations, maintains the accumulated observations in working memory, and iteratively updates the belief distribution over affordance regions to determine what to observe next until a reliable prediction is reached. On SceneFun3D, \method{} reaches 29.33 mAP and 23.72 mIoU, outperforming the previous best published results by 6.13 and 4.02 points. Code is available at \url{https://github.com/yangxianbin666/Affordharness}.
\end{abstract}

\section{Introduction}

Embodied agents operating in 3D environments need to recognize objects and also identify the fine-grained functional elements required for physical interaction~\citep{scenefun3d, geng2023gapartnet, zhou2026diffudepgrasp}. Given a natural language instruction, the agent needs to localize the target affordance, such as a door handle, drawer knob, switch, or socket, and predict its corresponding manipulation motion, including the motion type and motion axis~\citep{affordbot}. For example, an instruction such as \textit{close the door} refers to the door as the target object, but successful manipulation depends on identifying its \textit{handle} (3D mask), recognizing that the \textit{door swings} rather than slides (motion type), and estimating the \textit{vertical axis} about which it rotates (motion axis).

\begin{figure}[t]
    \centering
    \includegraphics[width=0.92\columnwidth]{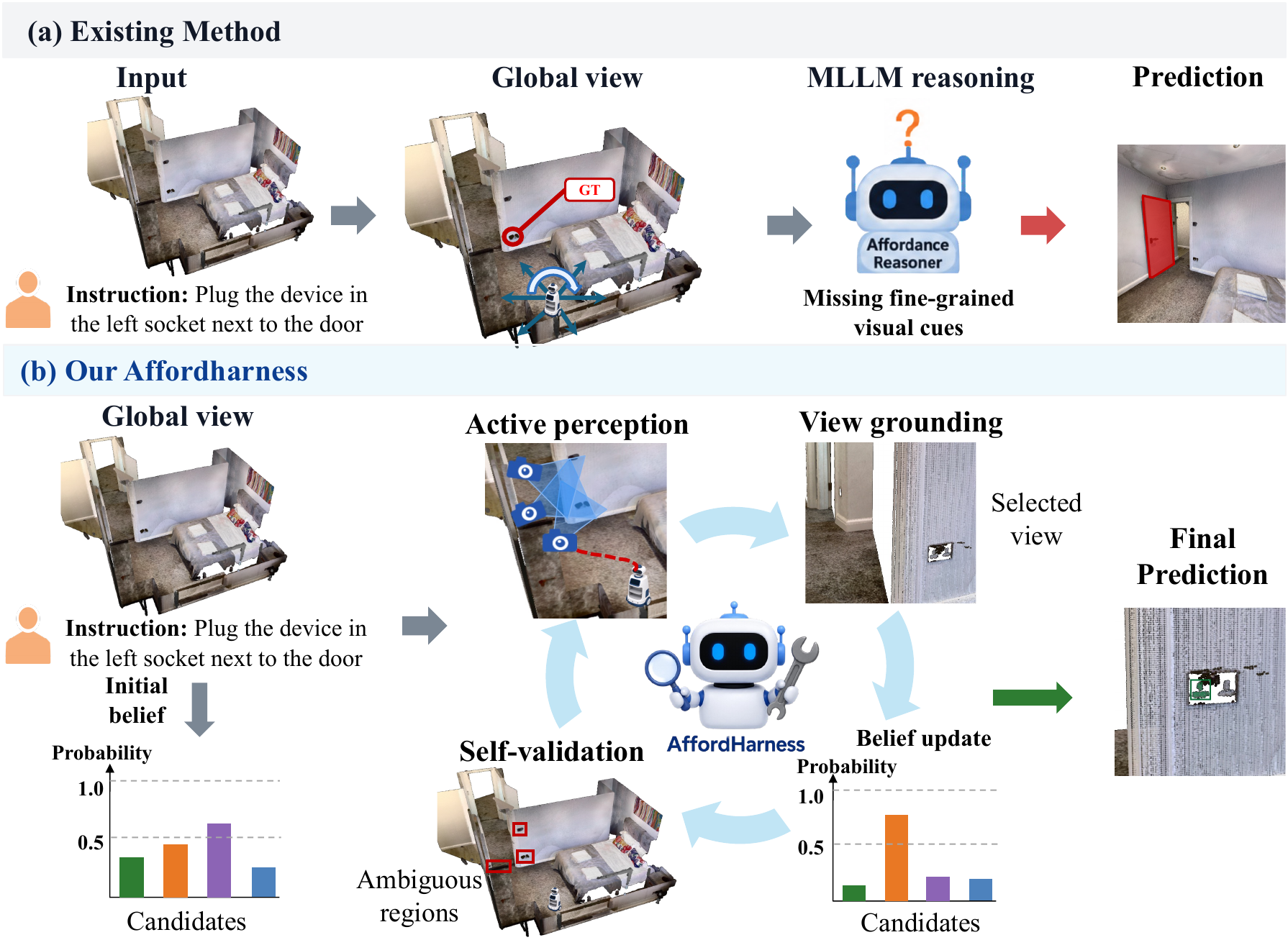}
    \caption{Why fine-grained manipulation requires a harness. Reasoning from the global observation often produces the wrong fine-grained affordance region. Instead of solving the task in a single-pass regime, \method{} enables iterative active perception by acquiring informative fine-grained observations, maintaining them in working memory, and updating the belief over candidate proposals to determine the next perception step until a reliable prediction is reached.}
    \label{fig:motivation}
\end{figure}

The 3D affordance mask determines the physical contact region and therefore serves as the prerequisite for predicting the correct motion type and motion axis~\citep{scenefun3d}. Even if the predicted motion is physically plausible, interacting with the wrong region leads to an invalid manipulation. The prior method~\citep{affordbot}  renders the 3D scene into a set of surround-view images and use a 3D segmentation model to generate candidate affordance regions. An MLLM then reasons jointly over the task instruction and the global observations to select one candidate region (Figure~\ref{fig:motivation}(a)). This pipeline follows a single-pass paradigm (perception–reasoning–answer): the visual observations are fixed to the initial global views, and the model must infer the answer solely from what is visible in this first observation.

Although the MLLM can perform loop reasoning over the same observations, repeated reasoning alone cannot recover information that was never perceived~\citep{wu2024v, PhysVLM-AVR}. If the fine-grained affordance is too distant or visually ambiguous in the initial observation, no amount of additional reasoning can reveal the missing visual evidence. Fine-grained embodied reasoning therefore requires the ability to actively acquire new visual evidence whenever the current observation is insufficient to distinguish the target. Humans naturally exhibit this behaviour, called active perception~\citep{activevla,bajcsy1988active,donnarumma2017action}: rather than committing after the first glance or following a fixed sequence of views, they first form provisional hypotheses, inspect regions that are most informative for distinguishing remaining alternatives, and continuously refine their understanding as new observations become available. 

However, the current fine-grained affordance reasoner cannot execute this iterative perception loop on its own~\citep{affordbot, seqafford}. It answers one prompt at a time, maintains no persistent state across interactions, and cannot actively control the camera to acquire new observations. 
We therefore place these capabilities in a
harness, shifting the focus from what the model itself can accomplish to how the surrounding infrastructure enables it to do so. Specifically, at each iteration, the MLLM answers a single focused question, while the harness orchestrates perception loops by deciding what to observe next and how the newly acquired evidence updates following iterations. 

We propose \method{}, a harness-based framework for 3D fine-grained embodied reasoning. As illustrated in Figure~\ref{fig:motivation}(b), \method{} starts from an initial belief distribution over candidate affordance proposals/regions generated during global perception and iteratively refines it through an active perception loop consisting of four steps: (1) self-validation, which identifies ambiguous affordance regions; (2) active perception, which actively acquires the informative fine-grained views; (3) view grounding, which selects and grounds the most informative view according to geometric criteria; and (4) belief update, which incorporates the selected view to update the belief distribution over the proposed regions. This process repeats until the ambiguity is resolved, for example, when only one candidate remains, or until a predefined observation budget is exhausted. Overall, our contributions are:
\begin{itemize}
    \item We introduce \method{}, a training-free harness framework that equips a frozen model with an iterative active perception loop for 3D fine-grained embodied reasoning. The harness enables the model to actively acquire new observations, update the belief over candidate affordance regions, and progressively reach a reliable prediction without updating any model parameters.

    \item We design a stateful perception loop consisting of self-validation, active perception, view grounding, and belief update. By maintaining accumulated fine-grained views in working memory, the harness preserves them across iterations, enabling iterative evidence accumulation for better adaptive perception planning.

    \item Extensive experiments on SceneFun3D demonstrate that \method{} consistently improves grounding accuracy. Our method achieves 29.33 mAP and 23.72 mIoU, outperforming the previous state of the art by +6.13 and +4.02 points, respectively. With Qwen3.5-9B, it reaches 27.60 mAP using only 2.64 observations per query on average.
\end{itemize}

\section{Related Work}

\paragraph{3D Affordance Understanding.}
Existing 3D affordance research localizes functional regions on object point clouds from affordance labels, interaction examples, or language queries~\citep{affordancenet, openad, IAGNet, MIFAG, LMAffordance3D}. SceneFun3D~\citep{scenefun3d} shifts affordance understanding to task-driven interaction in reconstructed indoor scenes and provides point-level masks and separately annotates the motion parameters required to manipulate the corresponding functional elements. Using SceneFun3D as a benchmark, Fun3DU introduces a training-free pipeline for task-driven functionality understanding and segmentation in 3D scenes~\citep{fun3du}. TASA~\citep{tasa} uses task-aware 2D guidance followed by geometric mask refinement to improve functional region segmentation. 
AffordBot~\citep{affordbot} introduces the 3D fine-grained embodied reasoning task, which requires jointly grounding the instruction-relevant 3D functional region and predicting its motion type and motion axis. It selects an instruction-relevant global observation from surrounding views and employs a tailored chain-of-thought reasoning paradigm to make predictions from this fixed observation. In contrast, \method{} enables a frozen MLLM to iteratively acquire new observations, and update its belief through active perception process.

\paragraph{MLLMs for 3D Reasoning.}
Existing methods differ in how 3D scene information is presented to the LLM. 3D-native MLLMs directly take point clouds as input~\citep{pointllm,ll3da,3d_llava,xiong20253ur,qi2024gpt4point}. Some methods fuse image features with 3D geometry into image tokens~\citep{llava3d,yu2025inst3d,xu2025argus}. Other works represent the scene through rendered images or frames of a 3D scene that can be processed by pretrained image-based MLLMs~\cite{xu2026multi,mllmfor3d,3dworld}. SeeGround selects a query-aligned rendering and combines it with spatial scene descriptions~\citep{li2025seeground}. AffordBot~\cite{affordbot} renders multiple views and asks an MLLM to select one instruction-relevant observation. In contrast, \method{} actively explores the 3D scene by identifying ambiguous candidates and acquiring observations that expose the missing visual evidence. The newly acquired evidence is then accumulated to guide subsequent reasoning, enabling more accurate affordance region selection and motion prediction. 

\paragraph{Active Perception for 3D Reasoning.}
Active perception allows an agent to acquire task-relevant observations rather than rely on a fixed visual input~\citep{bajcsy1988active}. PhysVLM-AVR extends this principle to MLLM reasoning by learning to acquire and integrate observations through sequential actions~\citep{PhysVLM-AVR}. In 3D embodied systems, MTU3D jointly learns visual grounding and frontier exploration for navigation~\citep{mtu3d}, while ActiveVLA and SaPaVe adjust viewpoints to improve robotic manipulation~\citep{activevla,liu2026sapave}. Our \method{} applies active perception to 3D fine-grained embodied reasoning through a harness around a frozen MLLM, using an externally maintained belief to decide what to observe next without extra training.

\begin{figure*}[t]
    \centering
    \includegraphics[width=1\textwidth]{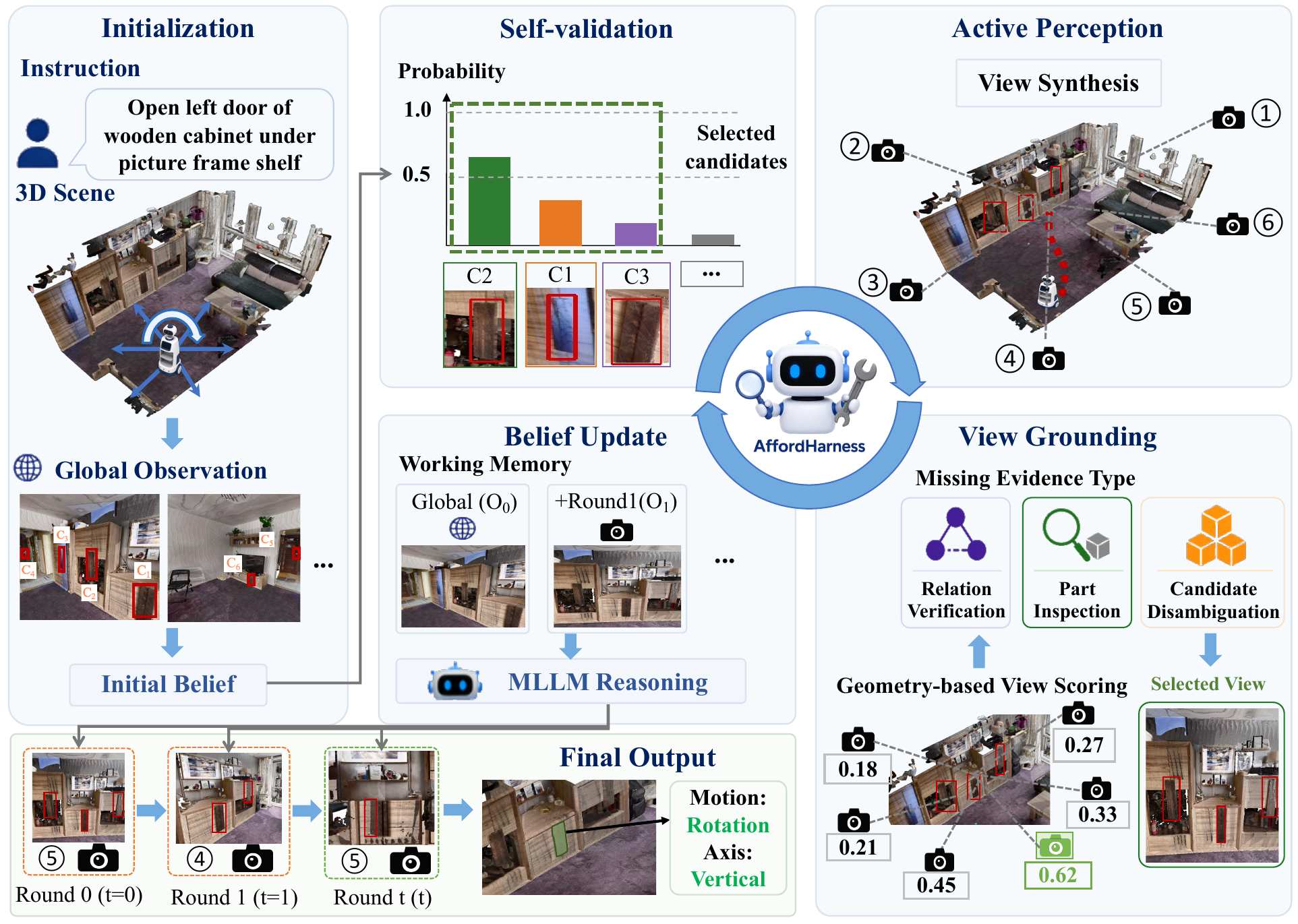}
    \caption{Overview of \method{}. The global observation initializes the belief and task prior. Each active round identifies unresolved proposals (Self-validation), routes the camera toward their 3D region (Active Perception), acquires a view suited to the missing evidence according to geometric criteria (View Grounding), and updates the persistent state (Belief Update). The updated state determines whether the harness continues or stops.}
    \label{fig:method_overview}
\end{figure*}

\section{Method}
\subsection{Problem Setup}

Consider a 3D point cloud scene $S$ and a natural-language instruction $q$ (e.g., ``close the door''). The 3D fine-grained embodied reasoning task requires an agent to identify the functional region (e.g., the door handle) in $S$ that is relevant to $q$ and predict the interaction motion (e.g., a rotation about the door's vertical hinge axis) associated with that region. The output is a set of structured triplets $\{(M_i,t_i,a_i)\}_{i=1}^{N}$, where $M_i$ is the 3D mask of the functional region, $t_i$ is the motion type, and $a_i$ is the motion axis.  Following prior work~\cite{affordbot}, a pretrained 3D segmentation model provides a set of predicted affordance candidates. The goal of the agent is to ground the most relevant candidate from the set of candidates and predict its corresponding motion.

\subsection{Overview}
We present \method{}, a stateful active perception harness framework that enables the model to iteratively validate its current prediction, acquire informative observations, and update its belief until the belief is sufficiently resolved for reliable embodied reasoning. The overview of \method{} is shown in Figure~\ref{fig:method_overview}. The system consists of four steps in the loop: self-validation, active perception, view grounding, and belief update. 
Given a 3D scene, we follow AffordBot~\cite{affordbot} for proposal generation and global observation selection. A pretrained 3D segmentation model first produces a proposal pool
$\mathcal P=\{p_i\}_{i=1}^{N_p}$, where $N_p$ is the number of proposals. Each proposal is associated with a 3D mask and a bounding box and is projected onto the rendered views with a persistent ID. We render a bank of surround-view images and use the MLLM to select the most instruction-relevant view as the global observation $O_0$.
Based on the instruction $q$ and the global observation $O_0$, the MLLM forms a compact candidate set $\mathcal C_q\subseteq\mathcal P$ and initializes the belief $B_0$. During the same initialization, we retain a task-relevant proposal set $\mathcal T_q\subseteq\mathcal P$ as a fixed spatial reference for camera routing and initialize the working memory as $\mathcal O_0=[O_0]$. The candidate set $\mathcal C_q$ contains the target hypotheses, while the task-relevant set $\mathcal T_q$ provides the surrounding task context.

The harness then performs a closed-loop process consisting of four steps: (1) \textit{Self-validation} examines the current belief distribution over candidate affordance proposals $\mathcal C_q$ to identify ambiguous candidates;
(2) \textit{Active perception} actively adjusts the camera position and orientation to acquire fine-grained views around ambiguous regions; (3) \textit{View grounding} grounds the best view that captures the task-required visual evidence according to geometric rules; and (4) \textit{Belief update} updates the belief distribution over candidate regions $\mathcal C_q$ using the newly grounded evidence (the newly acquired visual observations are stored in the working memory for subsequent iterations). This process repeats until the ambiguity is sufficiently reduced (e.g., only one candidate remains in the ambiguity set) or a predefined maximum number of iterations is reached. The target affordance proposal is selected, and its corresponding manipulation motion is predicted.

\subsection{Self-validation}
Self-validation verifies the current belief and identifies the candidates that remain uncertain. At initialization, the MLLM assigns a score $P_{\theta}(c\mid q,O_0)$ to each candidate $c\in\mathcal C_q$. We normalize these scores over the candidate set to obtain the initial belief:
\begin{equation}
    b_0(c)
    =
    \frac{
        P_{\theta}(c\mid q,O_0)
    }{
        \sum_{c'\in\mathcal C_q}
        P_{\theta}(c'\mid q,O_0)
    },
    \qquad c\in\mathcal C_q.
    \label{eq:initial_belief}
\end{equation}
where $\theta$ denotes the frozen MLLM parameters, $P_{\theta}(c\mid q,O_0)$ is the non-negative confidence score assigned to candidate $c$, and $b_0(c)$ is its normalized belief. At each round $t$, $b_t(c)$ denotes the current belief of candidate $c$, and the collection of these candidate-level beliefs forms $B_t$.

Let $N_q=|\mathcal C_q|$, and let $(c_t^{(1)},\ldots,c_t^{(N_q)})$ be the candidates in $\mathcal C_q$ ordered such that $b_t(c_t^{(1)})\geq\cdots\geq b_t(c_t^{(N_q)})$.
We then retain the shortest ranked prefix whose cumulative belief reaches a threshold $\rho\in(0,1]$:
\begin{equation}
    K_t
    =
    \min\left\{
        K\in\{1,\ldots,N_q\}
        \;\middle|\;
        \sum_{k=1}^{K} b_t(c_t^{(k)})\geq\rho
    \right\}.
    \label{eq:ambiguity_size}
\end{equation}
The resulting ambiguity set is
\begin{equation}
    \mathcal A_t
    =
    \left\{
        c_t^{(k)}
        \mid
        k=1,\ldots,K_t
    \right\},
    \label{eq:ambiguity_set}
\end{equation}
where $c_t^{(k)}$ denotes the candidate ranked $k$-th at round $t$, and $K_t=|\mathcal A_t|$ is the number of top-ranked candidates retained in the ambiguity set.

\subsection{Active Perception}
After identifying the ambiguous candidates, \method{} actively perceives the scene to identify the visual differences among them. Focusing only on the ambiguity set may lose the surrounding context of the task-relevant region. We combine the task-relevant set $\mathcal T_q$ with the current ambiguity set $\mathcal A_t$ to form the focus set $\mathcal F_t=\mathcal T_q\cup\mathcal A_t$.
The camera is then repositioned to acquire new observations that present the candidates in $\mathcal F_t$ more clearly. Let $\mathbf x_c\in\mathbb R^3$ denote the center of the 3D bounding box of candidate $c$. We compute the camera look-at point as the mean of these candidate centers:
\begin{equation}
    \boldsymbol{\mu}_t
    =
    \frac{1}{|\mathcal F_t|}
    \sum_{c\in\mathcal F_t}\mathbf x_c.
    \label{eq:camera_focus}
\end{equation}

At round $t$, we sample $N_v$ candidate camera poses at different azimuths around $\boldsymbol{\mu}_t$ and orient each camera toward this point to maximize the information of the scene. We render one image from each pose, producing the candidate view set $\mathcal V_t=\{V_{t,j}\}_{j=1}^{N_v}$ for subsequent view grounding ($N_v=6$ by default). The camera distance is adapted to the spatial extent of $\mathcal F_t$.
\subsection{View Grounding}
The $N_v$ candidate rendered views are obtained from the active perception operation. Yet, the quality of these views varies with the camera pose and the projected arrangement of the candidates in each view. We therefore introduce the view grounding operation to select the best view for observing the uncertain candidates. The view grounding operation evaluates the quality of each candidate view and selects the view that presents the candidates in $\mathcal A_t$ most clearly. Specifically, we introduce three view-quality measures for different evidence types using the 3D geometry of the candidates and their projections onto the rendered images (e.g., the projected area, visibility, and separation of the candidates). We prompt the MLLM with task-specific information (e.g., the task instruction and the working memory $\mathcal O_t$) to identify one of three missing evidence types: part inspection, relation verification, or candidate disambiguation. 

For each candidate view, we compute geometric cues from the projected
uncertain candidates, including their visibility, projected area,
image centering, and pairwise separation. Part inspection prioritizes
views that clearly present the relevant candidate regions. Relation
verification favors views that keep the candidates jointly visible
while preserving their projected spatial arrangement. Candidate
disambiguation favors views in which the uncertain candidates are
both visible and well separated. These geometric cues define an
evidence-specific view score $U_{\tau_t}(V)$, where $\tau_t$ denotes
the evidence type selected at round $t$. The selected view is
\begin{equation}
    V_t^{*}
    =
    \arg\max_{V\in\mathcal V_t}
    U_{\tau_t}(V).
    \label{eq:view_grounding}
\end{equation}
Further details are discussed in Appendix~\ref{supp:sec:method}.

\subsection{Belief Update}
\label{sec:belief_update}
The newly acquired observation focuses on the uncertain candidates. Although it may reveal fine-grained details that are not visible in the global observation, it may exclude the object identity, spatial relation, or reference object needed to interpret those details. Earlier observations may also contain complementary evidence, since different active-perception rounds can inspect different candidates or resolve different evidence deficits. We therefore update the working memory by appending each newly acquired observation:
\begin{equation}
    O_{t+1}=V_t^{*},
    \qquad
    \mathcal O_{t+1}
    =
    [\mathcal O_t,O_{t+1}].
    \label{eq:observation_memory}
\end{equation}
where $[\cdot]$ denotes an ordered observation sequence. Active-perception round $t$ selects $V_t^*$, which becomes the next observation $O_{t+1}$. The MLLM then re-scores the candidates from the instruction $q$ and the updated working memory $\mathcal O_{t+1}$.
We normalize these scores in the same way as Equation~\ref{eq:initial_belief} to obtain $b_{t+1}(c)$, and the collection of these probabilities forms $B_{t+1}$. The updated belief is then used to compute the new ambiguity set $\mathcal A_{t+1}$ and determine whether another observation is needed. The evidence is considered sufficient when $|\mathcal A_{t+1}|=1$ and the top-1 candidate remains the same across consecutive rounds. Otherwise, the updated state returns to self-validation, and the new ambiguity set changes the active perception focus and the view grounding process. 

To prevent indefinite acquisition, we set a maximum active-observation budget. Its value is specified in the experimental settings. Let $T\leq T_{\max}$ denote the number of active-perception rounds completed when the loop terminates. At termination, the final belief $B_T$ and the working memory $\mathcal O_T$ are used to determine the target candidate set $\widehat{\mathcal C}\subseteq\mathcal C_q$. The point-level masks of the candidates in $\widehat{\mathcal C}$ form the predicted functional regions. We then predict the corresponding motion type and axis for each candidate in $\widehat{\mathcal C}$ to form the final triplets. 

\section{Experiments}

\begin{table*}[!t]
\centering
\small
\renewcommand{\arraystretch}{0.90}
\setlength{\tabcolsep}{4pt}
\begin{tabular*}{0.9\textwidth}{@{\extracolsep{\fill}}cccccccc@{}}
\toprule
Method & Raw 2D & mIoU & mAP & AP$_{50}$ & AP$_{25}$ & AP$_{25}$+T & AP$_{25}$+TD \\
\midrule
OpenMask3D~\cite{openmask3d} & $\checkmark$ & -- & -- & 0.0 & 0.0 & -- & -- \\
LERF~\cite{lerf} & $\checkmark$ & -- & -- & 4.9 & 11.3 & -- & -- \\
OpenMask3D-F~\cite{scenefun3d} & $\checkmark$ & -- & -- & 8.0 & 17.5 & -- & -- \\
OpenIns3D~\cite{openins3d} & $\times$ & 0.0 & 0.0 & 0.0 & 0.0 & -- & -- \\
Fun3DU~\cite{fun3du} & $\checkmark$ & 11.5 & 6.1 & 12.6 & 23.1 & -- & -- \\
Fun3DU (+motion)~\cite{affordbot} & $\checkmark$ & 10.0 & 4.6 & 9.9 & 18.7 & 11.5 & 4.0 \\
AffordBot~\cite{affordbot} & $\times$ & 14.0 & 15.5 & 20.0 & 23.3 & 18.3 & 10.8 \\
TASA~\cite{tasa} & $\checkmark$ & 19.7 & 23.2 & 26.9 & 28.6 & -- & -- \\
\midrule
\method{} (Qwen3.5-9B) & $\times$ & 21.79 & 27.60 & 33.65 & 36.54 & 36.06 & 31.01 \\
\method{} (Qwen3.5-27B) & $\times$ & \textbf{23.72} & \textbf{29.33} & \textbf{36.78} & \textbf{39.66} & \textbf{39.18} & \textbf{33.41} \\
\bottomrule
\end{tabular*}
\caption{Results on the SceneFun3D validation split. Raw 2D indicates access to the original captured multi-view RGB frames rather than rendered observations. Results for previous methods are taken from their published papers.}
\label{tab:main_results}
\end{table*}

\subsection{Experimental Setup}

\paragraph{Dataset and Evaluation Metrics.} We evaluate our \method{} on the SceneFun3D dataset~\cite{scenefun3d}. To our knowledge, SceneFun3D is the only publicly available dataset that jointly provides point-level masks for fine-grained functional elements and their interaction motion types and axes in reconstructed 3D scenes. The dataset contains 230 scenes, with 200 scenes used for training and 30 scenes for validation. We follow the standard SceneFun3D train/validation partition and report results on the validation split. Following AffordBot~\cite{affordbot}, we report mean average precision (mAP) over mask intersection over union (IoU) thresholds from 0.50 to 0.95, AP50, AP25, and point-level mean IoU (mIoU) for target grounding. AP25+T also requires the correct motion type, while AP25+TD further requires correct motion type and motion-axis direction. 

\paragraph{Implementation details.}
We evaluate \method{} with frozen Qwen3.5-9B and Qwen3.5-27B
MLLMs~\cite{qwen3.5}. We follow the AffordBot baseline, using a
Mask3D instance segmenter~\cite{schult2023mask3d} initialized from
a ScanNet200-pretrained checkpoint and fine-tuned for SceneFun3D
affordance elements. The threshold $\rho$ is set to 0.85 by default.
We set the maximum number of active-perception rounds to
$T_{\max}=2$ to balance accuracy and observation budget. For motion
estimation, the MLLM first predicts the motion type and axis based on current information. We then verify predictions using an
interaction prior derived from the instruction and the predicted
affordance types. The detailed camera construction and motion verification, and hyperparameter settings are provided in Appendix~\ref{supp:sec:method}.

\subsection{Main Results}
We conduct our experiments on Qwen3.5-9B and Qwen3.5-27B and report the results of our \method{} and previous methods in Table \ref{tab:main_results}. With Qwen3.5-27B, \method{} achieves 29.33 mAP, 23.72 mIoU, 36.78 AP50, and 39.66 AP25, obtaining the best results across all metrics. Compared with TASA, the previous best grounding method,
\method{} improves mAP by 6.13 points, mIoU by 4.02 points, AP50 by
9.88 points, and AP25 by 11.06 points. Notably, \method{} achieves
these improvements using only rendered observations, without access
to the original captured RGB frames. The Qwen3.5-9B variant also outperforms the previous best grounding results, achieving 27.60 mAP, 21.79 mIoU, 33.65 AP50, and 36.54 AP25. Compared with TASA, it improves these metrics by 4.40, 2.09, 6.75, and 7.94 points, respectively. These gains show that \method{} consistently improves grounding across two MLLM scales while relying only on rendered observations.

\subsection{Ablation and Analysis}
We conduct all ablations with Qwen3.5-9B and focus on grounding metrics, as accurate target grounding is a critical prerequisite for motion estimation and downstream execution. Since the components studied in this section operate upstream of motion estimation, their contributions are directly reflected in grounding performance.

\noindent{\textbf{Ablation on key components.}} We conduct ablation studies to examine the contribution of the key components of \method{} on Qwen3.5-9B. We compare the baseline, the baseline with active perception, the full \method{}, and two variants that remove working memory or view grounding. The results are shown in Table~\ref{tab:progression}. Adding active perception improves mAP from 20.46 to 22.81 and mIoU from 16.82 to 19.04, showing that fine-grained observations are useful. However, active perception alone remains below the full harness, showing that acquiring new observations is insufficient without continuously integrating new evidence and adapting subsequent perception to the remaining uncertainty.

Removing working memory leads to a significant drop in performance, with mAP dropping to 19.47 and mIoU dropping to 16.94. This result is even lower than the baseline because removing working memory discards context information, such as the relations among proposals and differences in candidate appearance.
Without view grounding, the mAP drops significantly from 27.60 to 22.67 and mIoU drops from 21.79 to 18.42, showing that the view grounding is important for the system to select the most informative view for the next observation. 

\begin{table}[t]
\centering
\small
\setlength{\tabcolsep}{1.5pt}
\begin{tabular*}{0.9\columnwidth}{@{\extracolsep{\fill}}ccccc@{}}
\toprule
Variant & mAP & AP$_{50}$ & AP$_{25}$ & mIoU \\
\midrule
Baseline & 20.46 & 25.48 & 28.61 & 16.82 \\
$+$ active perception & 22.81 & 28.12 & 32.45 & 19.04 \\
\midrule
AffordHarness & \textbf{27.60} & \textbf{33.65} & \textbf{36.54} & \textbf{21.79} \\
$-$ working memory & 19.47 & 24.28 & 28.12 & 16.94 \\
$-$ view grounding & 22.67 & 28.37 & 31.25 & 18.42 \\
\bottomrule
\end{tabular*}
\caption{Ablation study of core components of \method{}. Acquiring a better view alone is insufficient and maintaining working memory is essential for integrating global and fine-grained views.}
\label{tab:progression}
\end{table}

\noindent{\textbf{Ablation on uncertainty-guided active perception.}} 
To figure out how active perception affects the performance of the system, we conduct ablation studies on the active perception module. We carefully compare three different active perception strategies: (1) global-view crop that crops the global view to a specific task-relevant region, as detailed in Appendix~\ref{supp:sec:global_crop}; (2) random focus that randomly selects proposals to focus on; and (3) our uncertainty-guided focus method that focuses on the most ambiguous proposals based on the current state. We report the results in Table~\ref{tab:active_focus}. The results show that all three active perception methods improve the performance of the system, with the uncertainty-guided focus method achieving the best performance. mAP improves from 20.46 to 27.60, and mIoU improves from 16.82 to 21.79.
These results show that the benefit of active perception does not come merely from acquiring an additional observation. It is more effective to direct the camera toward the small set of currently uncertain candidates and observe their visual differences than to inspect proposals without considering the system's current state.

\begin{figure}[t]
    \centering
    \includegraphics[width=0.85\columnwidth]{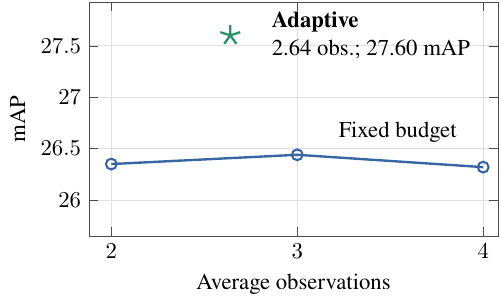}
    \caption{Grounding accuracy versus the average number of observations per query. The fixed-budget strategy uses the same predefined number of observations for every query, whereas \method{} determines whether another fine-grained observation is needed from the updated belief.}
    \label{fig:accuracy_cost}
\end{figure}

\begin{figure*}[t]
    \centering
    \includegraphics[width=1\textwidth]{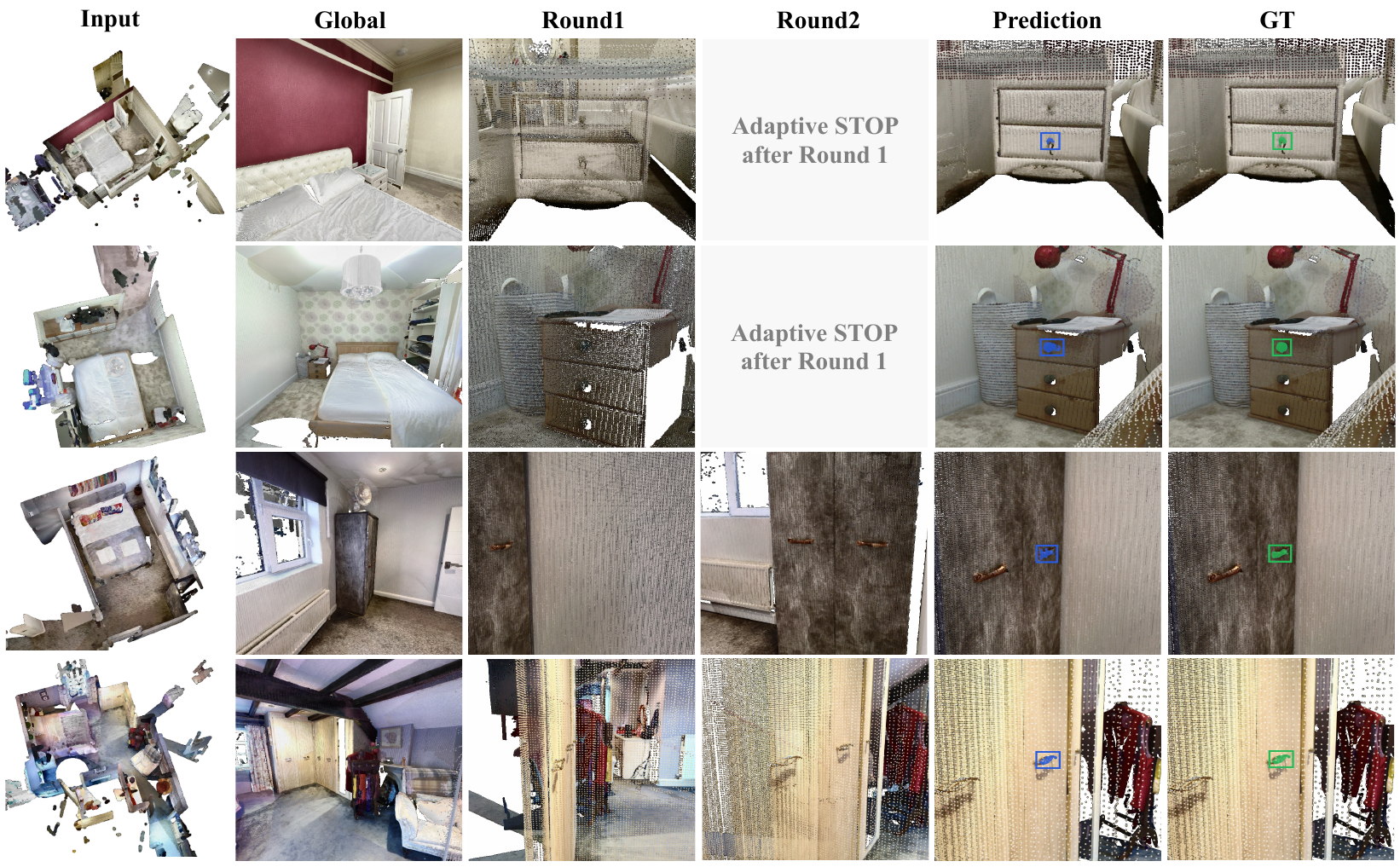}
    \caption{Observation trajectories produced by \method{}. Columns show the reconstructed scene, selected global view, first and second round views, final prediction, and ground truth. From top to bottom, the queries are ``Open the bottom drawer of the nightstand to the right of the bed,'' ``Open the second cabinet drawer with the globe on top,'' ``Open the left closet door next to the radiator,'' and ``Open the second from the right closet door.'' The first two examples stop after one round view; the remaining examples acquire a second view. Blue and green boxes mark the predicted and ground-truth regions.}
    \label{fig:qualitative}
\end{figure*}

\begin{table}[t]
\centering
\small
\setlength{\tabcolsep}{1.5pt}
\begin{tabular*}{0.9\columnwidth}{@{\extracolsep{\fill}}ccccc@{}}
\toprule
Active perception strategy & mAP & AP$_{50}$ & AP$_{25}$ & mIoU \\
\midrule
Baseline & 20.46 & 25.48 & 28.61 & 16.82 \\
\midrule
Global-view crop & 24.93 & 29.81 & 33.17 & 19.54 \\
Random proposal focus & 24.52 & 29.09 & 31.25 & 18.64 \\
Uncertainty-guided focus & \textbf{27.60} & \textbf{33.65} & \textbf{36.54} & \textbf{21.79} \\
\bottomrule
\end{tabular*}
\caption{Active perception ablation. Routing observations toward unresolved affordance proposals consistently improves grounding accuracy.}
\label{tab:active_focus}
\end{table}

\noindent{\textbf{Ablation on view grounding strategies.}} To figure out how view grounding affects the performance of the system, we conduct ablation studies on the view grounding module. We carefully compare three different view grounding strategies: (1) random view selection that randomly selects a fine-grained view, as in the \method{} variant without view grounding; (2) MLLM selection that selects the fine-grained view based on the MLLM's own reasoning; and (3) our geometry-based view grounding that selects the fine-grained view based on the geometry metrics. We report the results in Table~\ref{tab:view_grounding_ablation}. The results show that the view grounding strategies significantly affect the performance of the system. Our geometry-based view grounding achieves the best performance, improving mAP from 22.67 to 27.60 and mIoU from 18.42 to 21.79. The gap between MLLM selection and our geometry-based view grounding shows that selecting among similar views requires precise geometric comparison. These views often contain the same objects and differ only in small changes in candidate visibility and spatial separation. The MLLM must estimate these differences implicitly from image pixels, making its selection less precise across similar views~\cite{wang2024muirbench, fu2024blink}. 

\begin{table}[t]
\centering
\small
\setlength{\tabcolsep}{1.5pt}
\begin{tabular*}{0.9\columnwidth}{@{\extracolsep{\fill}}ccccc@{}}
\toprule
View grounding strategy & mAP & AP$_{50}$ & AP$_{25}$ & mIoU \\
\midrule
Random view selection & 22.67 & 28.37 & 31.25 & 18.42 \\
MLLM selection & 25.43 & 31.73 & 34.86 & 21.01 \\
Geometry grounding (Ours) & \textbf{27.60} & \textbf{33.65} & \textbf{36.54} & \textbf{21.79} \\
\bottomrule
\end{tabular*}
\caption{Comparison of view grounding strategies.}
\label{tab:view_grounding_ablation}
\end{table}

\noindent{\textbf{Analysis of adaptive observation strategy.}} We analyze our adaptive observation strategy, where the number of fine-grained observations is determined by the updated state and the maximum number of rounds, and compare it with fixed-budget strategies that use the same predefined number of observations for every query. We report the results in Figure~\ref{fig:accuracy_cost}. The results show that \method{} achieves better performance than the fixed-budget strategies. Our adaptive observation strategy achieves 27.60 mAP with an average of 2.64 observations per query, while the fixed-budget strategy achieves its best result of 26.44 mAP with three observations. Notably, a larger observation budget does not consistently lead to better performance for the fixed-budget strategy. In contrast, our adaptive observation strategy determines whether another fine-grained observation is needed from the updated belief, avoiding unnecessary observations and improving the performance of the system.

\subsection{Qualitative Results}

Figure~\ref{fig:qualitative} shows our four real trajectories. Each example begins with a global view and one or two fine-grained views following the actual inference trajectory. Notably, the global view often lacks fine-grained visual details, such as small drawer handles. The first round view provides the additional visual evidence needed for the model to make a more informed decision. The first two examples stop after one view because sufficient evidence has been acquired to identify the target. The last two examples acquire a second fine-grained view to disambiguate the remaining candidates. These examples illustrate how \method{} dynamically adapts its perception strategy to the uncertainty of each query, acquiring additional observations only when complementary evidence is needed.

\section{Conclusion}

We presented \method{}, a training-free harness for 3D fine-grained embodied reasoning. Rather than treating perception and reasoning as a single-pass process, \method{} equips a frozen MLLM with iterative active perception through ambiguity-aware observation acquisition, working memory, and belief updates. This enables the model to progressively gather missing visual evidence and resolve ambiguous affordance proposals without modifying the underlying model parameters. Extensive experiments on SceneFun3D demonstrate consistent improvements over strong baselines across different MLLMs. We hope this work highlights harness engineering as a practical direction for extending foundation models with stateful active perception for embodied reasoning.

\section*{Acknowledgments}
This work was supported by the National Natural Science Foundation of China (Grants 62322212, U25B2070, U23A20387, 62632011), the CAS Project for Young Scientists in Basic Research (YSBR-116), and in part by the Major Key Project of PCL under Grant PCL2025A14.

\bibliography{refs}

@inproceedings{affordbot,
 author = {Wang, Xinyi and Yang, Xun and Xu, Yanlong and Wu, Yuchen and Li, Zhen and Zhao, Na},
 booktitle = {Advances in Neural Information Processing Systems},
 editor = {D. Belgrave and C. Zhang and H. Lin and R. Pascanu and P. Koniusz and M. Ghassemi and N. Chen},
 pages = {140367--140387},
 publisher = {Curran Associates, Inc.},
 title = {AffordBot: 3D Fine-grained Embodied Reasoning via Multimodal Large Language Models},
 url = {https://proceedings.neurips.cc/paper_files/paper/2025/file/cd51b67dcb19db4e9f0022f500076b00-Paper-Conference.pdf},
 volume = {38},
 year = {2025}
}

@inproceedings{scenefun3d,
  title={Scenefun3d: Fine-grained functionality and affordance understanding in 3d scenes},
  author={Delitzas, Alexandros and Takmaz, Ayca and Tombari, Federico and Sumner, Robert and Pollefeys, Marc and Engelmann, Francis},
  booktitle={Proceedings of the IEEE/CVF Conference on Computer Vision and Pattern Recognition},
  pages={14531--14542},
  year={2024}
}

@inproceedings{geng2023gapartnet,
  title={Gapartnet: Cross-category domain-generalizable object perception and manipulation via generalizable and actionable parts},
  author={Geng, Haoran and Xu, Helin and Zhao, Chengyang and Xu, Chao and Yi, Li and Huang, Siyuan and Wang, He},
  booktitle={Proceedings of the IEEE/CVF conference on computer vision and pattern recognition},
  pages={7081--7091},
  year={2023}
}

@inproceedings{fun3du,
  title={Functionality understanding and segmentation in 3D scenes},
  author={Corsetti, Jaime and Giuliari, Francesco and Fasoli, Alice and Boscaini, Davide and Poiesi, Fabio},
  booktitle={Proceedings of the IEEE/CVF Conference on Computer Vision and Pattern Recognition},
  pages={24550--24559},
  year={2025}
}

@inproceedings{tasa,
  title={Task-aware 3D affordance segmentation via 2D guidance and geometric refinement},
  author={He, Lian and Liu, Meng and Ye, Qilang and Zhou, Yu and Deng, Xiang and Ding, Gangyi},
  booktitle={Proceedings of the AAAI Conference on Artificial Intelligence},
  volume={40},
  number={6},
  pages={4654--4662},
  year={2026}
}

@inproceedings{seqafford,
  title={Seqafford: Sequential 3d affordance reasoning via multimodal large language model},
  author={Yu, Chunlin and Wang, Hanqing and Shi, Ye and Luo, Haoyang and Yang, Sibei and Yu, Jingyi and Wang, Jingya},
  booktitle={Proceedings of the IEEE/CVF Conference on Computer Vision and Pattern Recognition},
  pages={1691--1701},
  year={2025}
}

@inproceedings{li2025seeground,
  title={Seeground: See and ground for zero-shot open-vocabulary 3d visual grounding},
  author={Li, Rong and Li, Shijie and Kong, Lingdong and Yang, Xulei and Liang, Junwei},
  booktitle={Proceedings of the Computer Vision and Pattern Recognition Conference},
  pages={3707--3717},
  year={2025}
}

@inproceedings{mtu3d,
  title={Move to understand a 3d scene: Bridging visual grounding and exploration for efficient and versatile embodied navigation},
  author={Zhu, Ziyu and Wang, Xilin and Li, Yixuan and Zhang, Zhuofan and Ma, Xiaojian and Chen, Yixin and Jia, Baoxiong and Liang, Wei and Yu, Qian and Deng, Zhidong and others},
  booktitle={Proceedings of the IEEE/CVF International Conference on Computer Vision},
  pages={8120--8132},
  year={2025}
}

@InProceedings{activevla,
    author    = {Liu, Zhenyang and Gu, Yongchong and Wang, Yikai and Xue, Xiangyang and Fu, Yanwei},
    title     = {ActiveVLA: Injecting Active Perception into Vision-Language-Action Models for Precise 3D Robotic Manipulation},
    booktitle = {Proceedings of the IEEE/CVF Conference on Computer Vision and Pattern Recognition (CVPR)},
    month     = {June},
    year      = {2026},
    pages     = {8141-8151}
}

@article{openmask3d,
  title={OpenMask3D: Open-Vocabulary 3D Instance Segmentation},
  author={Takmaz, Ayca and Fedele, Elisabetta and Sumner, Robert and Pollefeys, Marc and Tombari, Federico and Engelmann, Francis},
  journal={Advances in Neural Information Processing Systems},
  volume={36},
  pages={68367--68390},
  year={2023}
}

@inproceedings{lerf,
  title={Lerf: Language embedded radiance fields},
  author={Kerr, Justin and Kim, Chung Min and Goldberg, Ken and Kanazawa, Angjoo and Tancik, Matthew},
  booktitle={Proceedings of the IEEE/CVF international conference on computer vision},
  pages={19729--19739},
  year={2023}
}

@inproceedings{openins3d,
  title={Openins3d: Snap and lookup for 3d open-vocabulary instance segmentation},
  author={Huang, Zhening and Wu, Xiaoyang and Chen, Xi and Zhao, Hengshuang and Zhu, Lei and Lasenby, Joan},
  booktitle={European Conference on Computer Vision},
  pages={169--185},
  year={2024},
  organization={Springer}
}

@misc{qwen3.5,
    title  = {{Qwen3.5}: Towards Native Multimodal Agents},
    author = {{Qwen Team}},
    month  = {February},
    year   = {2026},
    url    = {https://qwen.ai/blog?id=qwen3.5}
}

@inproceedings{schult2023mask3d,
  title={Mask3d: Mask transformer for 3d semantic instance segmentation},
  author={Schult, Jonas and Engelmann, Francis and Hermans, Alexander and Litany, Or and Tang, Siyu and Leibe, Bastian},
  booktitle={2023 IEEE International Conference on Robotics and Automation (ICRA)},
  pages={8216--8223},
  year={2023},
  organization={IEEE}
}

@inproceedings{wu2024v,
  title={{$V^*$}: Guided visual search as a core mechanism in multimodal llms},
  author={Wu, Penghao and Xie, Saining},
  booktitle={Proceedings of the IEEE/CVF Conference on Computer Vision and Pattern Recognition},
  pages={13084--13094},
  year={2024}
}

@inproceedings{PhysVLM-AVR,
 author = {Zhou, Weijie and Xiong, Xuantang and Peng, Yi and Tao, Manli and Zhao, Chaoyang and Dong, Honghui and Tang, Ming and Wang, Jinqiao},
 booktitle = {Advances in Neural Information Processing Systems},
 editor = {D. Belgrave and C. Zhang and H. Lin and R. Pascanu and P. Koniusz and M. Ghassemi and N. Chen},
 pages = {3873--3906},
 publisher = {Curran Associates, Inc.},
 title = {PhysVLM-AVR: Active Visual Reasoning for Multimodal Large Language Models in Physical Environments},
 url = {https://proceedings.neurips.cc/paper_files/paper/2025/file/05e76d29b99b14f1c63fce1a93b4d4ec-Paper-Conference.pdf},
 volume = {38},
 year = {2025}
}

@article{bajcsy1988active,
  title={Active perception},
  author={Bajcsy, Ruzena},
  journal={Proceedings of the IEEE},
  volume={76},
  number={8},
  pages={966--1005},
  year={1988},
  publisher={IEEE}
}

@article{donnarumma2017action,
  title={Action perception as hypothesis testing},
  author={Donnarumma, Francesco and Costantini, Marcello and Ambrosini, Ettore and Friston, Karl and Pezzulo, Giovanni},
  journal={Cortex},
  volume={89},
  pages={45--60},
  year={2017},
  publisher={Elsevier}
}

@inproceedings{pointllm,
  title={Pointllm: Empowering large language models to understand point clouds},
  author={Xu, Runsen and Wang, Xiaolong and Wang, Tai and Chen, Yilun and Pang, Jiangmiao and Lin, Dahua},
  booktitle={European Conference on Computer Vision},
  pages={131--147},
  year={2024},
  organization={Springer}
}

@inproceedings{ll3da,
  title={Ll3da: Visual interactive instruction tuning for omni-3d understanding reasoning and planning},
  author={Chen, Sijin and Chen, Xin and Zhang, Chi and Li, Mingsheng and Yu, Gang and Fei, Hao and Zhu, Hongyuan and Fan, Jiayuan and Chen, Tao},
  booktitle={Proceedings of the IEEE/CVF conference on computer vision and pattern recognition},
  pages={26428--26438},
  year={2024}
}

@INPROCEEDINGS{llava3d,
  author={Zhu, Chenming and Wang, Tai and Zhang, Wenwei and Pang, Jiangmiao and Liu, Xihui},
  booktitle={2025 IEEE/CVF International Conference on Computer Vision (ICCV)}, 
  title={LLaVA-3D: A Simple Yet Effective Pathway to Empowering LMMs with 3D Capabilities}, 
  year={2025},
  volume={},
  number={},
  pages={4295-4305},
  doi={10.1109/ICCV51701.2025.00409}}

@inproceedings{3d_llava,
  title={3d-llava: Towards generalist 3d lmms with omni superpoint transformer},
  author={Deng, Jiajun and He, Tianyu and Jiang, Li and Wang, Tianyu and Dayoub, Feras and Reid, Ian},
  booktitle={Proceedings of the Computer Vision and Pattern Recognition Conference},
  pages={3772--3782},
  year={2025}
}

@article{xiong20253ur,
  title={3ur-llm: An end-to-end multimodal large language model for 3d scene understanding},
  author={Xiong, Haomiao and Zhuge, Yunzhi and Zhu, Jiawen and Zhang, Lu and Lu, Huchuan},
  journal={IEEE Transactions on Multimedia},
  year={2025},
  publisher={IEEE}
}

@inproceedings{qi2024gpt4point,
  title={Gpt4point: A unified framework for point-language understanding and generation},
  author={Qi, Zhangyang and Fang, Ye and Sun, Zeyi and Wu, Xiaoyang and Wu, Tong and Wang, Jiaqi and Lin, Dahua and Zhao, Hengshuang},
  booktitle={Proceedings of the IEEE/CVF Conference on Computer Vision and Pattern Recognition},
  pages={26417--26427},
  year={2024}
}

@inproceedings{affordancenet,
  title={3d affordancenet: A benchmark for visual object affordance understanding},
  author={Deng, Shengheng and Xu, Xun and Wu, Chaozheng and Chen, Ke and Jia, Kui},
  booktitle={proceedings of the IEEE/CVF conference on computer vision and pattern recognition},
  pages={1778--1787},
  year={2021}
}

@inproceedings{openad,
  title={Open-vocabulary affordance detection in 3d point clouds},
  author={Nguyen, Toan and Vu, Minh Nhat and Vuong, An and Nguyen, Dzung and Vo, Thieu and Le, Ngan and Nguyen, Anh},
  booktitle={2023 IEEE/RSJ International Conference on Intelligent Robots and Systems (IROS)},
  pages={5692--5698},
  year={2023},
  organization={IEEE}
}

@inproceedings{IAGNet,
  title={Grounding 3d object affordance from 2d interactions in images},
  author={Yang, Yuhang and Zhai, Wei and Luo, Hongchen and Cao, Yang and Luo, Jiebo and Zha, Zheng-Jun},
  booktitle={Proceedings of the IEEE/CVF International Conference on Computer Vision},
  pages={10905--10915},
  year={2023}
}

@inproceedings{MIFAG,
  title={Learning 2d invariant affordance knowledge for 3d affordance grounding},
  author={Gao, Xianqiang and Zhang, Pingrui and Qu, Delin and Wang, Dong and Wang, Zhigang and Ding, Yan and Zhao, Bin},
  booktitle={Proceedings of the AAAI Conference on Artificial Intelligence},
  volume={39},
  number={3},
  pages={3095--3103},
  year={2025}
}

@inproceedings{LMAffordance3D,
  title={Grounding 3d object affordance with language instructions, visual observations and interactions},
  author={Zhu, He and Kong, Quyu and Xu, Kechun and Xia, Xunlong and Deng, Bing and Ye, Jieping and Xiong, Rong and Wang, Yue},
  booktitle={Proceedings of the Computer Vision and Pattern Recognition Conference},
  pages={17337--17346},
  year={2025}
}

@inproceedings{yu2025inst3d,
  title={Inst3d-lmm: Instance-aware 3d scene understanding with multi-modal instruction tuning},
  author={Yu, Hanxun and Li, Wentong and Wang, Song and Chen, Junbo and Zhu, Jianke},
  booktitle={Proceedings of the Computer Vision and Pattern Recognition Conference},
  pages={14147--14157},
  year={2025}
}

@article{xu2025argus,
  title={Argus: Leveraging multiview images for improved 3-d scene understanding with large language models},
  author={Xu, Yifan and Zhang, Chao and Jiang, Hanqi and Wang, Xiaoyan and Ma, Ruifei and Li, Yiwei and Wu, Zihao and Li, Zeju and Liu, Xiangde},
  journal={IEEE Transactions on Neural Networks and Learning Systems},
  year={2025},
  publisher={IEEE}
}

@misc{liu2026sapave,
  title={Sapave: Towards active perception and manipulation in vision-language-action models for robotics},
  author={Liu, Mengzhen and Zhou, Enshen and Chi, Cheng and Han, Yi and Rong, Shanyu and Chen, Liming and Wang, Pengwei and Wang, Zhongyuan and Zhang, Shanghang},
  journal={arXiv preprint arXiv:2603.12193},
  year={2026}
}

@article{xu2026multi,
  title={Multi-View Images Suffice 3D Reasoning Through Chain-of-Thought Selection and Question-Guided Fusion},
  author={Xu, Boqiang and Wu, Jinlin and Zhang, Wei and Su, Chenyang and Liang, Jian and Sun, Zhenan and Lei, Zhen},
  journal={IEEE Transactions on Image Processing},
  year={2026},
  publisher={IEEE}
}

@inproceedings{mllmfor3d,
 author = {Huang, Jiaxin and Chen, Runnan and Li, Ziwen and Gao, Zhengqing and He, Xiao and Guo, Yandong and Gong, Mingming and Liu, Tongliang},
 booktitle = {Advances in Neural Information Processing Systems},
 editor = {D. Belgrave and C. Zhang and H. Lin and R. Pascanu and P. Koniusz and M. Ghassemi and N. Chen},
 pages = {54961--54984},
 publisher = {Curran Associates, Inc.},
 title = {MLLM-For3D: Adapting Multimodal Large Language Model for 3D Reasoning Segmentation},
 url = {https://proceedings.neurips.cc/paper_files/paper/2025/file/4f0a2a0b2ca6ffd5c8d5de26d3e8d54d-Paper-Conference.pdf},
 volume = {38},
 year = {2025}
}

@inproceedings{3dworld,
 author = {Zheng, Duo and Huang, Shijia and Li, Yanyang and Wang, Liwei},
 booktitle = {Advances in Neural Information Processing Systems},
 editor = {D. Belgrave and C. Zhang and H. Lin and R. Pascanu and P. Koniusz and M. Ghassemi and N. Chen},
 pages = {20560--20586},
 publisher = {Curran Associates, Inc.},
 title = {Learning from Videos for 3D World: Enhancing MLLMs with 3D Vision Geometry Priors},
 url = {https://proceedings.neurips.cc/paper_files/paper/2025/file/1d8dc55c1f6cf124af840ce1d92d1896-Paper-Conference.pdf},
 volume = {38},
 year = {2025}
}

@article{wang2024muirbench,
  title={Muirbench: A comprehensive benchmark for robust multi-image understanding},
  author={Wang, Fei and Fu, Xingyu and Huang, James Y and Li, Zekun and Liu, Qin and Liu, Xiaogeng and Ma, Mingyu Derek and Xu, Nan and Zhou, Wenxuan and Zhang, Kai and others},
  journal={arXiv preprint arXiv:2406.09411},
  year={2024}
}

@inproceedings{fu2024blink,
  title={Blink: Multimodal large language models can see but not perceive},
  author={Fu, Xingyu and Hu, Yushi and Li, Bangzheng and Feng, Yu and Wang, Haoyu and Lin, Xudong and Roth, Dan and Smith, Noah A and Ma, Wei-Chiu and Krishna, Ranjay},
  booktitle={European Conference on Computer Vision},
  pages={148--166},
  year={2024},
  organization={Springer}
}

@inproceedings{zhou2026diffudepgrasp,
  title={{DiffuDepGrasp}: Diffusion-based Depth Noise Modeling Empowers {Sim2Real} Robotic Grasping},
  author={Zhou, Yingting and Cui, Wenbo and Liu, Weiheng and Chen, Guixing and Li, Haoran and Zhao, Dongbin},
  booktitle={2026 IEEE International Conference on Robotics and Automation (ICRA)},
  pages={2593--2600},
  year={2026},
  organization={IEEE}
}

\clearpage
\appendix
\setcounter{table}{0}
\setcounter{figure}{0}
\setcounter{algorithm}{0}
\setcounter{equation}{0}
\renewcommand{\thetable}{S\arabic{table}}
\renewcommand{\thefigure}{S\arabic{figure}}
\renewcommand{\thealgorithm}{S\arabic{algorithm}}
\renewcommand{\theequation}{S\arabic{equation}}

\section{Limitations and Future Work}
\label{supp:sec:limitations}
We discuss the limitations of \method{} and directions for future work.
\paragraph{Limitations.}
Although our experiments demonstrate that \method{} improves MLLM performance on 3D fine-grained reasoning tasks, the approach has several limitations. As in AffordBot~\citep{affordbot}, its effectiveness is partly determined by the quality of the proposal and candidate sets, as quantified by the oracle analysis in Section~\ref{supp:sec:oracle}. \method{} requires no additional training in the perception loop, but it relies on an upstream segmentation model. Accordingly, ``training-free'' in our setting refers specifically to the \method{} harness: the upstream model used to generate proposals is pretrained and is not trained as part of our method. We study active perception over a reconstructed 3D environment rather than online exploration in a physical environment. The active-perception step generates and selects among multiple candidate views rather than directly predicting the next camera pose, because the frozen MLLM is used as a perception and reasoning module rather than as a trained control policy. This design is less flexible when adapting to new situations. The ambiguity and stopping mechanisms rely on candidate confidence scores produced by the MLLM. These scores may be overconfident and are not necessarily indicative of correctness.

\paragraph{Future Work.}
Active perception and harness engineering are broad and long-established
paradigms. We focus on a concrete instantiation for fine-grained 3D
affordance reasoning: a frozen MLLM is equipped with ambiguity-aware
observation acquisition, working memory, belief updates, and adaptive
stopping. Future work should extend active perception and harness engineering
to broader embodied tasks, including training active perception policies,
extending working memory beyond a single inference episode, and integrating
active perception with physical interaction. Our work takes a step toward
building stateful embodied models; further work is needed to demonstrate the
generality of the proposed harness abstraction across embodied tasks.

\section{Method and Implementation Details}
\label{supp:sec:method}
We provide additional implementation details of \method{} and the
baseline used in the ablation study. Algorithm~\ref{supp:alg:inference}
summarizes the overall inference procedure.
\subsection{Details of Dataset}
\label{supp:sec:dataset}

SceneFun3D~\citep{scenefun3d} contains 710 high-resolution reconstructions of
real indoor environments and more than 14.8K annotations of fine-grained
functional elements. Each element is associated with a point-level 3D mask,
an affordance label, a free-form task instruction, and its interaction
motion. The motion annotation specifies the motion type (translation or
rotation), a 3D axis direction, and an axis origin. Although the dataset also provides
registered RGB-D frames, \method{} uses only point cloud data.

Following AffordBot~\citep{affordbot}, we use its task-driven 230-scene
curation, with 200 scenes for training and 30 scenes for validation. The
filtered split contains 2,480 training instructions and 416 validation
instructions. The upstream proposal generator is trained on the training
split, and all reported experiments use the same validation split. At
inference time, the harness receives the instruction and predicted
affordance proposals without access to the ground-truth target or motion
annotation. We follow the AffordBot motion vocabulary by mapping the dominant component of the annotated 3D direction to a horizontal or vertical axis. Translational motion additionally retains the inward or outward orientation.

\subsection{Details of Belief Formation}
\label{supp:sec:belief}
At each round, we convert the persistent proposal IDs in
$\mathcal C_q=\{c_i\}_{i=1}^{N_q}$ into a constrained multiple-choice
interface. Each candidate $c_i$ is assigned a fixed single-token option
label $a_i$ (e.g., \texttt{A}, \texttt{B}, or \texttt{C}) within the
inference episode. The prompt presents the instruction $q$, the
accumulated observation memory $\mathcal O_t$, and the correspondence
between option labels and proposal IDs, and asks the MLLM to return only
the label of the most likely proposal. Let
$z_t(a_i\mid q,\mathcal O_t)$ denote the first-token logit assigned to
option $a_i$. We normalize the logits over the candidate options to
obtain
\begin{equation}
    b_t(c_i)
    =
    \frac{
        \exp\!\left(z_t(a_i\mid q,\mathcal O_t)\right)
    }{
        \sum_{j=1}^{N_q}
        \exp\!\left(z_t(a_j\mid q,\mathcal O_t)\right)
    }.
    \label{supp:eq:belief_extraction}
\end{equation}

The normalized scores are then mapped back from the option labels to
their persistent proposal IDs, yielding the belief
$B_t=\{b_t(c_i)\}_{i=1}^{N_q}$. The option labels serve only as a
scoring interface; proposal identities remain unchanged across
observations and active-perception rounds. We use $B_t$ as a relative
confidence distribution over the current candidates.

\begin{algorithm}[t]
\caption{\method{} inference. Stage labels and parenthetical equation numbers
refer to the corresponding components and equations in the main paper.}
\label{supp:alg:inference}
\begin{algorithmic}[1]
\Require Scene $S$, instruction $q$, maximum active rounds $T_{\max}$,
belief threshold $\rho$, candidate views per round $N_v$
\Statex \textbf{Initialization}
\State Generate the proposal pool $\mathcal P$ and persistent proposal IDs.
\State Select the global observation $O_0$ and initialize
$\mathcal C_q$, $\mathcal T_q$, $B_0$, and $\mathcal O_0=[O_0]$
\hfill \textit{(Eq.~(1))}.
\For{$t=0,\ldots,T_{\max}-1$}
    \Statex \hspace{\algorithmicindent}\textbf{Self-validation}
    \State Construct $\mathcal A_t$ from $B_t$
    \hfill \textit{(Eqs.~(2)--(3))}.
    \If{\Call{Stop}{$B_t$, prediction history}}
        \State \textbf{break}
    \EndIf
    \Statex \hspace{\algorithmicindent}\textbf{Active Perception}
    \State Set the focus region $\mathcal F_t=\mathcal T_q\cup\mathcal A_t$.
    \State Compute $\boldsymbol\mu_t$ and render $\mathcal V_t$ around it
    \hfill \textit{(Eq.~(4))}.
    \Statex \hspace{\algorithmicindent}\textbf{View Grounding}
    \State Predict missing evidence type
    $\tau_t\in\{\mathrm{part},\mathrm{relation},\mathrm{disambiguation}\}$.
    \State Select $V_t^*=\arg\max_{V\in\mathcal V_t}U_{\tau_t}(V)$
    \hfill \textit{(Eq.~(5))}.
    \Statex \hspace{\algorithmicindent}\textbf{Belief Update}
    \State Append $V_t^*$ to $\mathcal O_t$ \hfill \textit{(Eq.~(6))}.
    \State Re-score candidates and update $B_{t+1}$
    \hfill \textit{(Eq.~(1))}.
\EndFor
\Statex \textbf{Final Prediction}
\State Decode target proposal set $\widehat{\mathcal C}$.
\State Predict and verify motion type and axis for each selected target.
\State \Return structured target--motion triplets.
\end{algorithmic}
\end{algorithm}

\subsection{Determining the Task-relevant Set}
\label{supp:sec:task_relevant}

The task-relevant set $\mathcal T_q$ provides a stable spatial reference for
active perception. While the candidate set $\mathcal C_q$ contains proposals that may be selected as the
answer, $\mathcal T_q$ identifies the physical object region that should
remain observable. It may therefore contain the target part, its supporting
object, or nearby interaction elements.

We first prompt the MLLM with the instruction $q$ to produce an object-first
plan $\pi_q$. The plan summarizes the target object, the expected interaction
part, the spatial cue, and the interaction intent. Given $\pi_q$, the selected
global observation $O_0$, and the persistent IDs and 3D information of the
proposal candidates, the MLLM then returns at most three proposals that
belong to the same physical object or its immediate interaction region. With
$f_\theta^{\mathrm{coarse}}$ denoting this frozen MLLM call, we write
\begin{equation}
\mathcal T_q
=
\operatorname{ValidTopK}\!\left(
f_\theta^{\mathrm{coarse}}(q,O_0,\pi_q,\mathcal C_q),
K=3
\right),
\label{supp:eq:task_relevant_set}
\end{equation}
where \textsc{ValidTopK} removes duplicated or invalid IDs while preserving
their returned order. Prompt budgeting retains at most 24 proposal entries,
with the initial global hypothesis always included.

\subsection{Details of View Scores}
\label{supp:sec:view_scores}

The routed cameras observe the same region but may differ substantially in
how clearly they present the unresolved proposals. We first define a
proposal-level quality that captures whether a proposal is in frame,
unoccluded, sufficiently large, and close to the image center. For proposal
$c$ and view $v$, $R_{\mathrm{frame}}(c,v)$ is the fraction of its mask
points that project inside the image, and $R_{\mathrm{vis}}(c,v)$ is the
fraction of these in-frame points that pass the depth-buffer visibility
test. We use a depth tolerance of $10^{-3}$. The visible projected points
define an axis-aligned 2D box whose area, normalized by the image area, is
$A_{\mathrm{proj}}(c,v)$. Its proximity to the image center is measured by
\begin{equation}
R_{\mathrm{center}}(c,v)
=
\max\left(
0,\,
1-\frac{\lVert \mathbf m(c,v)-\mathbf m_I\rVert_2}
{\tfrac{1}{2}\sqrt{W^2+H^2}}
\right),
\label{supp:eq:center_score}
\end{equation}
where $\mathbf m(c,v)$ and $\mathbf m_I$ are the centers of the projected
box and image, respectively, and $W=H=680$. Combining these factors gives
the proposal presentation quality
\begin{equation}
Q_v(c)
=
R_{\mathrm{frame}}(c,v)R_{\mathrm{vis}}(c,v)
\sqrt{A_{\mathrm{proj}}(c,v)}R_{\mathrm{center}}(c,v).
\label{supp:eq:proposal_view_quality}
\end{equation}
We set $Q_v(c)=0$ when the proposal mask is empty, outside the image, or
fully occluded.

Geometry is evaluated over a compact scoring set $\mathcal S_t$ containing
up to the four highest-ranked proposals in $\mathcal A_t$. If no ambiguity
proposal is available, the current focus proposals are used instead. Since
proposal size varies substantially, we normalize each proposal across the
routed view set $\mathcal V_t$:
\begin{equation}
\widetilde Q_v(c)
=
\frac{Q_v(c)}
{\max\!\left(\max_{u\in\mathcal V_t}Q_u(c),10^{-8}\right)}.
\label{supp:eq:normalized_view_quality}
\end{equation}
The normalized qualities are summarized by their mean and minimum:
$Q_{\mathrm{mean}}(v)$ measures how well the view presents the scoring set
on average, while $Q_{\mathrm{joint}}(v)$ measures its least visible member.
To quantify whether competing proposals can be distinguished in the image,
we additionally compute their mean projected separation $D(v)$:
\begin{align}
Q_{\mathrm{mean}}(v)
&=
\frac{1}{|\mathcal S_t|}
\sum_{c\in\mathcal S_t}\widetilde Q_v(c),\\
Q_{\mathrm{joint}}(v)
&=
\min_{c\in\mathcal S_t}\widetilde Q_v(c),\\
D(v)
&=
\frac{1}{\binom{|\mathcal S_t|}{2}}
\sum_{\substack{c,c'\in\mathcal S_t\\c<c'}}
\left(1-\operatorname{IoU}_{2D}(b_c^v,b_{c'}^v)\right),
\label{supp:eq:projected_separation}
\end{align}
where $b_c^v$ is the visible projected box. We set $D(v)=0$ when fewer
than two candidates are available. The three evidence-specific utilities
used in our experiments are

\begin{align}
U_{\mathrm{part}}(v)
&=
0.75Q_{\mathrm{mean}}(v)
+0.25Q_{\mathrm{joint}}(v),
\label{supp:eq:part_score}\\
U_{\mathrm{relation}}(v)
&=
0.55Q_{\mathrm{joint}}(v)
+0.45D(v),
\label{supp:eq:relation_score}\\
U_{\mathrm{disambiguation}}(v)
&=
Q_{\mathrm{joint}}(v)D(v).
\label{supp:eq:disambiguation_score}
\end{align}

Part inspection favors a view that presents all proposals clearly while
giving greater weight to average fine-grained quality. Relation verification
places more weight on joint visibility so that the compared proposals remain
visible together, while retaining their projected arrangement. Candidate
disambiguation uses a product so that a view receives a high score only when
the unresolved proposals are both jointly visible and spatially separated.

\subsection{Camera Construction and Parameters}
\label{supp:sec:camera}

The focus set determines both where the next observation should look and
the spatial scale at which it should be acquired. Let $\mathbf x_c$ and
$\mathbf d_c$ denote the center and side lengths of the 3D bounding box of
proposal $c\in\mathcal F_t$. We use the mean proposal center as the look-at
point as in the main paper:
\begin{equation}
\boldsymbol\mu_t
=
\frac{1}{|\mathcal F_t|}
\sum_{c\in\mathcal F_t}\mathbf x_c.
\label{supp:eq:camera_target}
\end{equation}
To adapt the camera distance to the size of the focused region, we first
compute its maximum proposal extent
\begin{equation}
e_t
=
\max_{c\in\mathcal F_t}\lVert\mathbf d_c\rVert_\infty,
\qquad
r_t
=
\max(r_{\min},\gamma e_t),
\label{supp:eq:camera_radius}
\end{equation}
where $\gamma=3.0$ and $r_{\min}=0.8$. Thus, a small functional element is
not observed from an unnecessarily distant camera, while a larger focus
region receives sufficient spatial coverage.

We construct a complete horizontal ring of $N_v$ target-facing cameras
around $\boldsymbol\mu_t$. For view index $j\in\{0,\ldots,N_v-1\}$, the
azimuth and camera position are
\begin{equation}
\theta_{t,j}
=
\frac{2\pi j}{N_v},
\qquad
\mathbf o_{t,j}
=
\boldsymbol\mu_t+
\begin{bmatrix}
r_t\cos\theta_{t,j}\\
r_t\sin\theta_{t,j}\\
h
\end{bmatrix},
\label{supp:eq:camera_ring}
\end{equation}
where $h=0.15$ is a fixed vertical lift. Every camera is oriented toward
$\boldsymbol\mu_t$ using the positive $z$-axis as the up direction. The
candidate cameras are uniformly distributed over the ring. All poses are
rendered, and the view score in Section~\ref{supp:sec:view_scores} selects
the observation written into memory.

All fine-grained observations use a $680\times680$ perspective rendering with a
$50^\circ$ field of view, near and far planes of $0.01$ and $1000.0$, a
point-splat radius of $0.007$, and at most $10$ points per pixel. We do not
pre-filter poses using a learned validity or collision model. Instead, all
ring poses are rendered, and out-of-frame or occluded proposals receive zero
proposal quality through the depth-buffer test described in
Section~\ref{supp:sec:view_scores}. 

\begin{table}[t]
\centering
\small
\setlength{\tabcolsep}{4pt}
\begin{tabularx}{\columnwidth}{@{}lX@{}}
\toprule
Parameter & Main setting \\
\midrule
Azimuths & $2\pi j/N_v$, starting from the positive $x$-axis \\
Vertical lift $h$ & $0.15$ \\
Field of view & $50^\circ$ \\
Radius & $\max(0.8,3.0e_t)$; no maximum clipping \\
Image resolution & $680\times680$ \\
Near / far planes & $0.01/1000.0$ \\
Point rendering & Radius $0.007$; at most 10 points per pixel \\
\bottomrule
\end{tabularx}
\caption{Camera and rendering parameters used in the main experiments.}
\label{supp:tab:camera_parameters}
\end{table}

\subsection{Motion Verification}
\label{supp:sec:motion}

Motion estimation should be conditioned on the resolved functional part. The
action verb alone does not determine the motion mechanism: for example,
``open'' may require translating a drawer or rotating a hinged door. We
therefore predict motion only after the harness has determined the final
target candidate $\hat c$.

We directly prompt the same frozen MLLM with the instruction, the final target
ID, its supporting visual evidence, and the retained candidates' 3D
information. The MLLM returns a motion type and axis in JSON. The type is
either translation (\texttt{trans}) or rotation (\texttt{rot}). Translation
uses a horizontal or vertical direction together with
\texttt{inwards}/\texttt{outwards}, while rotation uses a horizontal or
vertical axis. The scene $x$- and $y$-axes are horizontal and the $z$-axis is
vertical.

We apply a lightweight interaction-prior check using only the
instruction and the predicted affordance label of $\hat c$. For example,
opening and closing a drawer correspond to outward and inward translation,
while opening or closing a door corresponds to rotation about a vertical
axis. A prior replaces the complete type--axis pair only when its confidence
is at least $0.78$; otherwise, the MLLM prediction is kept. This check uses no
ground-truth annotation.

\subsection{Global-View Crop Baseline}
\label{supp:sec:global_crop}

To determine whether the improvement comes simply from magnifying details
already present in the global observation, we construct the global-view crop
baseline reported in the main-paper active-perception ablation. It keeps the same candidate state, belief update, and final decision process as our method, but replaces active view rendering with a 2D crop from the selected global view. The crop can enlarge visible details, but it cannot change occlusion or reveal evidence outside the original viewpoint.

The instruction-conditioned global and coarse predictions first identify the
task-relevant candidate region. We then reuse the selected global image
without constructing a new camera. The crop is obtained from the joint 2D
extent of the red proposal annotations in this image. We expand this extent
in both image dimensions, clip it to the image boundary, and use the result
as the only fine-grained observation. The original proposal boxes and IDs are
preserved; no proposal is re-rendered. The detailed setting is presented in
Table~\ref{supp:tab:global_crop}.

\begin{table}[t]
\centering
\small
\setlength{\tabcolsep}{4pt}
\begin{tabularx}{\columnwidth}{@{}lX@{}}
\toprule
Global-crop item & Exact value or rule \\
\midrule
Source global view & Instruction-selected $680\times680$ global rendering \\
Focus proposals & Up to three proposals from the global and coarse task hypotheses \\
Crop region & Joint bounding rectangle of detected red proposal annotations \\
Crop expansion & $0.55$ of the annotation width and height; at least 16 pixels per side \\
Minimum crop size & $0.28$ of the original width and height \\
Boundary handling & Coordinates are clipped to the source-image boundary \\
Resize & None; the cropped image keeps its native resolution \\
Additional observation & One crop; no new camera rendering or fine-grained view selection \\
Fallback & Use the original global image if no red annotation is detected or the crop covers at least $95\%$ of both image dimensions \\
\bottomrule
\end{tabularx}
\caption{Reproducible specification of the global-view crop baseline.}
\label{supp:tab:global_crop}
\end{table}

\section{Additional Analysis}
\label{supp:sec:analysis}
\label{supp:sec:affordbot_controlled}
\begin{table*}[t]
\centering
\small
\begin{tabular*}{0.85\textwidth}{@{\extracolsep{\fill}}llrrrrrr@{}}
\toprule
Backbone & Method & mIoU & mAP & AP$_{50}$ & AP$_{25}$ &
AP$_{25}$+T & AP$_{25}$+TD \\
\midrule
Qwen3.5-9B
& AffordBot & 16.82 & 20.46 & 25.48 & 28.61 & 19.47 & 6.01 \\
Qwen3.5-9B
& \method{} & \textbf{21.79} & \textbf{27.60} & \textbf{33.65} &
\textbf{36.54} & \textbf{36.06} & \textbf{31.01} \\
\midrule
Qwen3.5-27B
& AffordBot & 19.87 & 25.12 & 30.29 & 33.65 & 24.52 & 18.03 \\
Qwen3.5-27B
& \method{} & \textbf{23.72} & \textbf{29.33} & \textbf{36.78} &
\textbf{39.66} & \textbf{39.18} & \textbf{33.41} \\
\bottomrule
\end{tabular*}
\caption{Complete controlled comparison with AffordBot using the same MLLM
backbone and predicted affordance proposals.}
\label{supp:tab:affordbot_controlled}
\end{table*}

\subsection{Controlled Comparison with Baseline}

To separate the contribution of the harness from MLLM scaling, we rerun
AffordBot~\citep{affordbot} with the same Qwen3.5-9B and Qwen3.5-27B
backbones used by \method{}. All methods are evaluated on the same validation
split with predicted affordance proposals.
Table~\ref{supp:tab:affordbot_controlled} reports the resulting controlled
comparison.

\subsection{Effect of Motion Verification}
\label{supp:sec:motion_ablation}

We isolate motion verification for both AffordBot and \method{} by keeping
the selected target proposals, visual observations, and raw MLLM motion
outputs fixed. The unverified variant directly uses the normalized motion
type and axis returned by the MLLM, whereas the verified variant additionally
applies the deterministic interaction prior described in
Section~\ref{supp:sec:motion}. Thus, each paired comparison changes only the post-prediction verification step.
For AffordBot, verification improves AP$_{25}$+T from 19.47
to 28.12 and AP$_{25}$+TD from 6.01 to 23.08. For \method{}, the
corresponding scores improve from 25.48 to 36.06 and from 8.17 to 31.01. These results show that motion verification contributes substantially to the final motion metrics, while leaving all grounding metrics unchanged. The grounding improvements of AffordHarness therefore arise independently of this post-prediction verification.

\begin{table}[!tb]
\centering
\small
\begin{tabular*}{\columnwidth}{@{\extracolsep{\fill}}lrrrrrr@{}}
\toprule
Ver. & mIoU & mAP & AP$_{50}$ & AP$_{25}$ &
AP$_{25}$+T & AP$_{25}$+TD \\
\midrule
\multicolumn{7}{@{}l}{AffordBot (Qwen3.5-9B)} \\
No & 16.82 & 20.46 & 25.48 & 28.61 & 19.47 & 6.01 \\
Yes & 16.82 & 20.46 & 25.48 & 28.61 & \textbf{28.12} &
\textbf{23.08} \\
\midrule
\multicolumn{7}{@{}l}{\method{} (Qwen3.5-9B)} \\
No & 21.79 & 27.60 & 33.65 & 36.54 & 25.48 & 8.17 \\
Yes & 21.79 & 27.60 & 33.65 & 36.54 & \textbf{36.06} &
\textbf{31.01} \\
\bottomrule
\end{tabular*}
\caption{Effect of motion verification on AffordBot and \method{} with
Qwen3.5-9B.}
\label{supp:tab:motion_verification_ablation}
\end{table}

\subsection{Oracle Analysis}
\label{supp:sec:oracle}

To separate proposal quality from the subsequent reasoning process, we
evaluate both methods using ground-truth affordance proposals. This setting removes mask-quality errors generated by the proposal generator. Under the same oracle proposal pool, \method{} improves mAP by 5.79 points, AP$_{50}$ by 4.33 points, AP$_{25}$ by 2.40 points, and mIoU by 2.96 points. The gain therefore remains when using ground-truth proposals, showing that active observation improves target selection rather than only compensating for noisy proposal masks. The oracle results also show that proposal quality is an important factor in overall performance: mAP increases from 27.60 to 56.08 when ground-truth proposals are used.

\begin{table}[!tb]
\centering
\small
\setlength{\tabcolsep}{4pt}
\begin{tabularx}{\columnwidth}{@{}Xrrrr@{}}
\toprule
Method & mIoU & mAP & AP$_{50}$ & AP$_{25}$ \\
\midrule
AffordBot (Qwen3.5-9B) & 50.73 & 50.29 & 52.16 & 54.81 \\
\method{} (Qwen3.5-9B) & \textbf{53.69} & \textbf{56.08} &
\textbf{56.49} & \textbf{57.21} \\
\bottomrule
\end{tabularx}
\caption{Grounding results with ground-truth affordance proposals.}
\label{supp:tab:oracle_upper_bound}
\end{table}

\noindent\begin{minipage}{\columnwidth}
\centering
\includegraphics[width=\columnwidth]{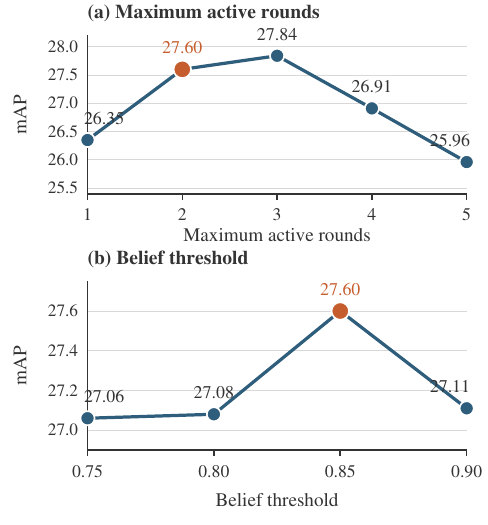}
\captionof{figure}{Sensitivity to (a) the maximum number of active rounds
($T_{\max}$) and (b) the belief threshold ($\rho$) with Qwen3.5-9B. Orange
markers denote the default settings, $T_{\max}=2$ and $\rho=0.85$.}
\label{supp:fig:parameter_sensitivity}
\end{minipage}

\subsection{Sensitivity to Key Hyperparameters}
\label{supp:sec:tmax}
In the main paper, we set the maximum number of active-perception rounds to 2, considering the trade-off between accuracy and acquisition cost. We also set the belief threshold to 0.85, which controls the ambiguity set used by the stopping rule. Figure~\ref{supp:fig:parameter_sensitivity} shows the sensitivity of mAP to these two hyperparameters. Performance improves from 26.35 mAP with one active round to 27.60 with the default two rounds, and reaches 27.84 with three rounds. The 0.24-point difference between two and three rounds is small, while further rounds reduce accuracy. We therefore use $T_{\max}=2$ to limit acquisition cost while retaining most of the improvement from iterative observation.

Across $\rho\in\{0.75,0.80,0.85,0.90\}$, mAP varies by at most 0.54 points and reaches its highest value of 27.60 at the default $\rho=0.85$. This result shows that the method is stable under moderate changes to the belief threshold.

\subsection{Analysis by Target Size}
\label{supp:sec:global_target_size}

A central motivation for active perception is that fine-grained affordance
targets occupy only a small region in the global observation and are difficult
for a one-shot method to resolve. To test this, we stratify each query by the
projected size of its ground-truth target in the global observation selected
by AffordBot. This directly measures the visual condition available to the
baseline. We project the ground-truth 3D target mask onto the same
$680\times680$ camera plane, retain visible points using the depth buffer, and
define the normalized area of their 2D bounding box as
\begin{equation}
A_q =
\frac{(x_{\max}-x_{\min})(y_{\max}-y_{\min})}{680^2}.
\label{supp:eq:global_target_size}
\end{equation}

If no ground-truth point is visible in the selected global observation, we
assign the query to the \emph{Out-of-view} group and set $A_q=0$. We exclude
these queries from the size-stratified comparison because invisibility is
different from a small projected target. For the remaining 334 visible
targets, we sort $A_q$ and divide the queries into three equal-frequency
groups.

\begin{table*}[!tb]
\centering
\small
\begin{tabular*}{\textwidth}{@{\extracolsep{\fill}}lrrrrrr@{}}
\toprule
Projected size & $N$ & AffordBot mAP & \method{} mAP &
$\Delta$mAP & $\Delta$AP$_{25}$ & $\Delta$mIoU \\
\midrule
Small  & 112 & 20.18 & 29.91 & \textbf{+9.73} &
\textbf{+12.50} & \textbf{+8.49} \\
Medium & 111 & 24.41 & 33.06 & +8.65 & +8.11 & +5.94 \\
Large  & 111 & 29.64 & 38.65 & +9.01 & +9.91 & +4.55 \\
\bottomrule
\end{tabular*}
\caption{Grounding performance stratified by the projected size of the
ground-truth target in the global observation selected by AffordBot.
Out-of-view targets are excluded from this comparison.}
\label{supp:tab:global_target_size_results}
\end{table*}

AffordBot mAP increases from 20.18 on small targets to 29.64 on large targets,
showing that small projected affordance targets are more difficult to resolve
from the global observation. \method{} improves all three groups and obtains
its largest gains on small targets: +9.73 mAP, +12.50 AP$_{25}$, and +8.49
mIoU. Although the gains are not strictly monotonic, this result supports our
motivation that targeted fine-grained observations are particularly useful when the
global observation under-resolves the target region.

\subsection{Effect of Working Memory}
\label{supp:sec:working_memory}
To isolate the effect of working memory, we compare two variants of \method{} with Qwen3.5-9B. Both variants retain the global observation. \emph{Global + current fine-grained view} retains scene-level context but discards fine-grained evidence acquired in earlier rounds, whereas the full working memory retains the global observation and all previous fine-grained observations in acquisition order. The results are reported in Table~\ref{supp:tab:working_memory}.

\begin{table*}[!tb]
\centering
\small
\begin{tabular*}{\textwidth}{@{\extracolsep{\fill}}lrrrrrr@{}}
\toprule
Observation input & mAP & AP$_{50}$ & AP$_{25}$ & AP$_{25}$+T &
AP$_{25}$+TD & mIoU \\
\midrule
Global + current fine-grained view & 26.49 & 32.45 & 35.58 & 34.86 & 29.57 & 20.55 \\
Global + all fine-grained views (ours) & \textbf{27.60} & \textbf{33.65} &
\textbf{36.54} & \textbf{36.06} & \textbf{31.01} & \textbf{21.79} \\
\bottomrule
\end{tabular*}
\caption{Effect of retaining previous fine-grained observations with Qwen3.5-9B.}
\label{supp:tab:working_memory}
\end{table*}

Retaining earlier fine-grained observations consistently improves all metrics over
using only the global and current fine-grained views. The gains are 1.11 mAP, 1.20
AP$_{50}$, 0.96 AP$_{25}$, 1.20 AP$_{25}$+T, 1.44 AP$_{25}$+TD, and 1.24
mIoU. This shows that observations acquired in earlier rounds provide
complementary evidence beyond the most recent fine-grained view.

\subsection{Detailed Budget Accounting}
\label{supp:sec:observation_budget}
We define \emph{closed-loop} policy acquires one fine-grained observation, appends it to working memory, updates the candidate belief, and only then selects the next observation. The fixed-budget result in the main paper uses closed-loop fixed-2. Both closed-loop fixed-2 and \method{} acquire one
fine-grained observation per round and update the belief before the next round.
Fixed-2 always executes two rounds, even when the first observation is already
sufficient. \method{} instead uses the same maximum budget of two rounds and
may stop after the first; if it continues, the updated ambiguity and routing
state determine the second observation.

\begin{table*}[!tb]
\centering
\small
\begin{tabular*}{\textwidth}{@{\extracolsep{\fill}}lrrrrrr@{}}
\toprule
Method & mAP & AP$_{50}$ & AP$_{25}$ & AP$_{25}$+T &
AP$_{25}$+TD & mIoU \\
\midrule
Closed-loop fixed-2
& 26.44 & 32.45 & 34.38 & 33.41 & 28.12 & 20.78 \\
\method{} adaptive $\leq 2$
& \textbf{27.60} & \textbf{33.65} & \textbf{36.54} &
\textbf{36.06} & \textbf{31.01} & \textbf{21.79} \\
\bottomrule
\end{tabular*}
\caption{Grounding accuracy under forced two-round closed-loop acquisition
and the adaptive setting used in the main paper. Both methods update the
belief after each acquired fine-grained observation; fixed-2 always executes the
second round, whereas the adaptive setting may stop or revise its routing
state from the intermediate belief.}
\label{supp:tab:fixed2_accuracy}

\vspace{7pt}

\begin{tabularx}{\textwidth}{@{}Xrrr@{}}
\toprule
Average quantity per query & AffordBot & Closed-loop fixed-2 &
\method{} adaptive $\leq 2$ \\
\midrule
Fine-grained candidate views rendered before selection
& 0.00 & 12.00 & 9.85 \\
All rendered views, with the global view bank amortized
& 0.58 & 12.58 & 10.43 \\
Fine-grained views selected and added as evidence
& 0.00 & 2.00 & 1.64 \\
Views stored in working memory at termination
& 1.00 & 3.00 & \textbf{2.64} \\
Distinct camera views shown to the MLLM
& 8.00 & 10.00 & 9.64 \\
MLLM inference calls across all stages
& 3.00 & 12.45 & 11.98 \\
Image inputs summed over all MLLM calls
& 10.00 & 30.24 & 28.69 \\
\bottomrule
\end{tabularx}
\caption{Average per-query rendering, evidence-memory, and MLLM cost for the
main-paper budget comparison. Closed-loop fixed-2 always executes two
sequential rounds, whereas adaptive $\leq 2$ may stop after the first. We render $N_v=6$ fine-grained candidate views in each active-perception round; the global view-bank cost is amortized over the instructions in each scene.}
\label{supp:tab:observation_budget}
\end{table*}

Table~\ref{supp:tab:fixed2_accuracy} reports the corresponding grounding
accuracy. Compared with the forced two-round policy, adaptive acquisition
improves mAP by 1.16 points, AP$_{50}$ by 1.20 points, AP$_{25}$ by 2.16
points, AP$_{25}$+T by 2.65 points, AP$_{25}$+TD by 2.89 points, and mIoU by
1.01 points. This result shows that the gain does not come from placing two
fine-grained observations in the same prompt. Instead, \method{} uses the result of
one round to decide whether and how to perform the next round.

Table~\ref{supp:tab:observation_budget} separates three different costs.
Rendered candidate views are the fine-grained images generated before geometric
view selection. Only the selected fine-grained view is added to working memory.
``Distinct camera views'' counts each camera pose once, whereas ``image
inputs'' counts an image again whenever it is reused in a later MLLM call.
Thus, an unselected fine-grained candidate contributes to rendering cost but not to
the evidence memory, while a retained view may contribute to several MLLM
image inputs.

Relative to fixed-2, adaptive stopping reduces fine-grained candidate rendering by 17.9\%, total rendering by 17.1\%, selected fine-grained evidence by 17.9\%, and terminal working-memory size by 11.9\%. It also reduces cumulative MLLM image inputs by 5.1\%. The smaller change in the number of MLLM calls reflects the shared initialization and final prediction calls, which are required regardless of when active acquisition stops. AffordBot shows the surround-view candidates during global-view selection but retains only the selected global observation, explaining why it shows eight distinct camera views while storing one evidence view.

\FloatBarrier
\section{Key Prompt Templates}
\label{supp:sec:prompts}

We report only the two prompts that implement the central feedback loop in
\method{}: candidate-belief scoring and missing-evidence routing. The
surrounding-view selector follows AffordBot and is not repeated. The
initialization and motion-prediction details are described in
Sections~\ref{supp:sec:task_relevant} and
\ref{supp:sec:motion}, respectively. Runtime values are shown in braces. All
calls use temperature zero with model thinking disabled.

\subsection{Candidate Belief Extraction and Update}
\label{supp:sec:prompt_belief}

Persistent proposal IDs are mapped to neutral single-token option letters.
The mapping is fixed within an inference episode. The same prompt is used to
initialize $B_0$ from the global observation and to update $B_t$ from the
accumulated working memory.

\begin{promptbox}{Candidate belief scoring}
\textbf{System.} You are a candidate selection scorer for 3D affordance
grounding. Return exactly one capital letter and no other text.

\textbf{User prompt.} [Images: the selected global observation followed by
all acquired fine-grained observations in acquisition order. At initialization,
only the global observation is provided.]

\medskip
\noindent
Instruction: \texttt{\{instruction\}}

\noindent
The first image provides scene context, object identity, and spatial anchors.
Later images provide closer evidence about small parts, proposal labels, and
differences among unresolved candidates. Combine the observations in order.
Use a fine-grained view only when its evidence is visible and consistent with the
global context.

\medskip
\noindent
Candidate options:

\noindent
\texttt{A: ID \{proposal ID\}}\\
\texttt{B: ID \{proposal ID\}}\\
\texttt{\ldots}

\medskip
\noindent
Choose the single option whose proposal best matches the instruction.

\noindent
Valid letters: \texttt{\{option letters\}}

\noindent
Output rule: return one capital letter only.
\end{promptbox}

The MLLM generates one token with log probabilities enabled. We collect the
first-token logits of the valid option letters, normalize them over the
listed options, and map the resulting scores back to persistent proposal
IDs. This produces $B_t$ as described in
Section~\ref{supp:sec:belief}. Stopping is computed by the harness from the
updated belief, leader stability, and $T_{\max}$; it is not requested from
the MLLM.

\subsection{Missing-Evidence Routing}
\label{supp:sec:prompt_evidence_router}

This call selects the evidence type used by the geometric view score. It does
not select a candidate, image index, or camera pose.

\begin{promptbox}{Missing-evidence routing}
\textbf{System.} You are the evidence-skill router in an active 3D affordance
reasoning harness. Return exactly one valid JSON object and no other text.

\textbf{User prompt.} [Images: the observations accumulated so far.]

\medskip
\noindent
The ambiguous candidate IDs are fixed for this call. Diagnose what evidence
is still missing and invoke exactly one visual evidence skill. Do not change
or answer with candidate IDs, select an image, or produce camera coordinates.

\begin{itemize}
    \item \texttt{PART\_INSPECTION}: fine-part appearance, boundary,
    visibility, or proposal-label evidence is unclear.
    \item \texttt{RELATION\_VERIFICATION}: a spatial or ordinal relation
    among the unresolved candidates remains unclear.
    \item \texttt{CANDIDATE\_DISAMBIGUATION}: several candidates remain
    plausible without a decisive part or relation test.
\end{itemize}

\noindent
Choose relation verification when the unresolved candidates must be compared
by their relative spatial arrangement. Otherwise, choose part inspection when
fine-grained appearance is unclear, and use candidate disambiguation for
direct comparison.

\medskip
\noindent
Instruction: \texttt{\{instruction\}}

\noindent
Ambiguous candidate IDs: \texttt{\{ambiguity IDs\}}

\noindent
Current belief summary: \texttt{\{leader, ambiguity set, and ranked option
probabilities\}}

\noindent
Candidate options: \texttt{\{letter-to-ID option mapping\}}

\medskip
\noindent
Output JSON format:

\noindent
\texttt{\{"skill":}\\
\texttt{"RELATION\_VERIFICATION|PART\_INSPECTION|}\\
\texttt{CANDIDATE\_DISAMBIGUATION",}\\
\texttt{"reason": "one short sentence"\}}
\end{promptbox}

\end{document}